\documentclass[10pt,twocolumn,letterpaper]{article}

\usepackage{cvpr}              

\usepackage[T1]{fontenc}
\usepackage[utf8]{inputenc}
\usepackage{textcomp,array,cuted}

\usepackage{stfloats}

\definecolor{cvprblue}{rgb}{0.21,0.49,0.74}
\usepackage[pagebackref,breaklinks,colorlinks,allcolors=cvprblue]{hyperref}

\def\confName{CVPR}
\def\confYear{2027}

\title{DetailTune4D: A Plug-in for Refining Local Detail in Dynamic Gaussian Models}

\author{Deliang Wang, Chenxu Zhang, Lei Zhang}

\usepackage{multirow}
\begin{document}
\maketitle
\begin{strip}
\centering
\includegraphics[width=.96\textwidth]{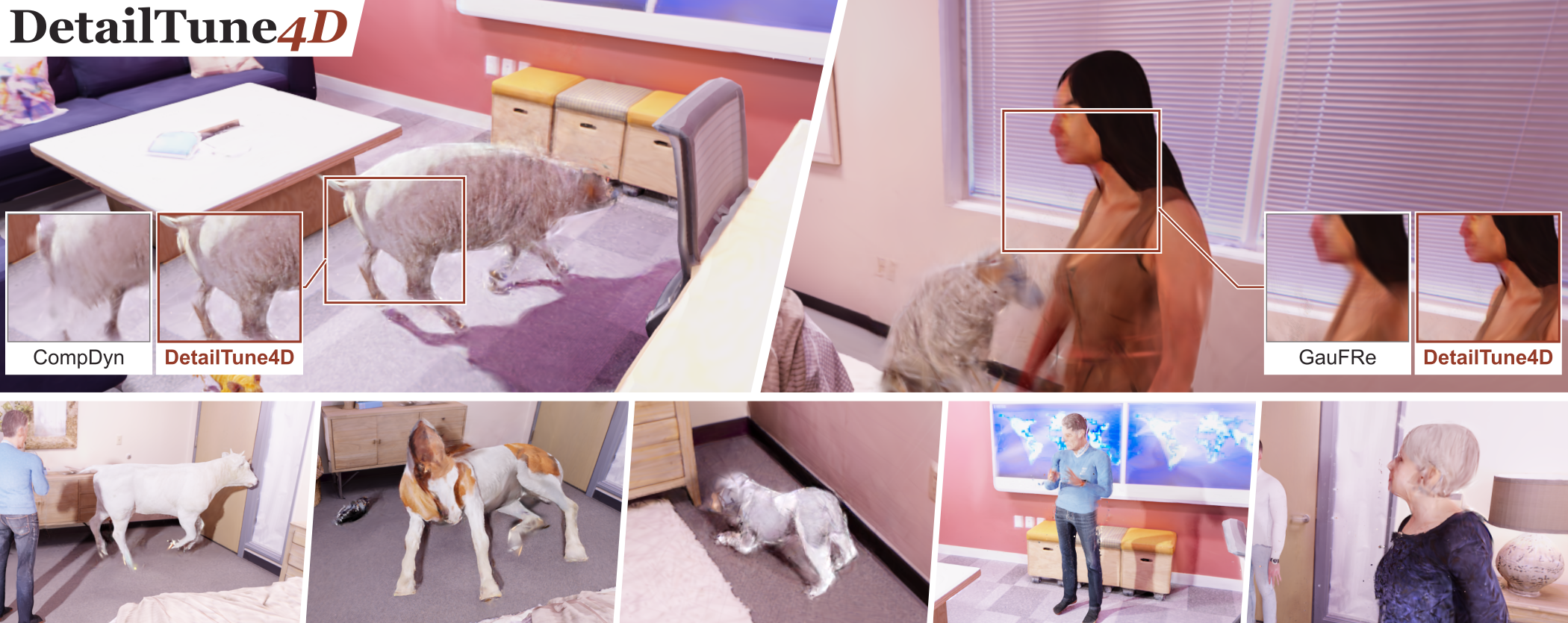}
\captionsetup{hypcap=false}
\captionof{figure}{\textbf{An exhibition of DetailTune4D in a held-out camera view.} Each inset pair shows the same backbone, camera, time and crop after the same number of additional updates. In the native CompDyn rendering, the sheep's hind leg appears blurred and incomplete. DetailTune4D renders the leg with a clearer, more complete outline. In the GauFRe example, the woman's profile separates more clearly from the blinds. The lower row shows refined views from another five sequences.}
\captionsetup{hypcap=true}
\label{fig:1}
\end{strip}

\begin{abstract}
Monocular dynamic scene reconstruction aims to generate a 4D scene from a single video. Dynamic Gaussian models can reproduce motion, but fine contours and textures may be lost in novel views. This loss often occupies only a few pixels and is difficult to perceive. We therefore construct a dedicated Obs4D benchmark with clear local detail loss across seven synthetic scenes to evaluate how faithfully monocular reconstructions perform. To further refine these local details across diverse dynamic Gaussian models, we propose DetailTune4D, a plug-in optimized jointly with each pretrained backbone and the original training video. The plug-in uses trajectories from the backbone to coordinate attribute updates among Gaussians with similar motion, and allows asymmetric deformation within selected Gaussians. Experiments on Obs4D across nine backbones show that DetailTune4D raises PSNR by 0.62 dB and reduces LPIPS-VGG by 2.6\% for full-image evaluation, and by 1.03 dB and 12.4\% for tracked local evaluation.
\end{abstract}

\section{Introduction}
\label{sec:introduction}

Monocular dynamic scene reconstruction aims to recover the 3D structure and motion of a scene from a single video, enabling rendering from novel viewpoints. Recent dynamic Gaussian models have made considerable progress by representing scenes with moving 3D Gaussian primitives~\cite{katsumata2024compact,liang2025gaufre,wang2025shape}. However, fine contours and subtle textures may become blurred or disappear in novel views, even when they are clearly visible in the reference frames. This problem is particularly challenging for details only visible in a few input frames, where limited visual information makes it difficult to recover their geometry and appearance. As shown in \cref{fig:1}, CompDyn~\cite{katsumata2024compact} reconstructs the overall shape of the sheep, yet the contour of its hind leg becomes blurred against the surrounding floor.

Such local reconstruction errors are difficult to assess using conventional image-level evaluation. Since fine details occupy only a small portion of an image, improvements in large background areas can increase overall image metrics even when these details remain poorly reconstructed.
Existing evaluation protocols~\cite{li2023dynibar,gao2022monocular} have considered the reconstruction quality of full images and moving regions, which, however, do not explicitly track the reconstruction quality of individual fine details over time. Although local image crops can provide a more focused evaluation, fixed crop locations cannot consistently capture the same details when the target moves.
To this end, we introduce \textbf{Obs4D}, a benchmark built on seven synthetic scenes from Dynamic Replica~\cite{karaev2023dynamicstereo}. With known surface trajectories, we collect 18 under-reconstructed detail regions and track their locations in a held-out camera view. This benchmark enables evaluation across different models using identical local crops, providing a more focused assessment of fine contours and subtle textures.

Recovering these missing details presents two challenges in dynamic Gaussian representations. \textit{First}, a single contour may be formed by multiple overlapping Gaussians~\cite{kerbl20233d}, whose positions, scales, and opacities collectively determine the final appearance. When a contour appears blurred, adjusting an individual Gaussian primitive is often insufficient to recover it. Moreover, since these primitives move over time, any correction made to them should account for their movement relationships to maintain the coherence of the local structure. \textit{Second}, conventional Gaussians retain symmetric density distributions, which limit their flexibility in representing irregular local structures.

To address these challenges, we propose \textbf{DetailTune4D}, a plug-in for pretrained dynamic Gaussian models to refine local details. Specifically, we develop \textit{Relation-Guided Attribute Coordination (RGAC)} to exploit trajectories predicted by the backbone to associate Gaussians with similar motion through shared anchors. These anchors coordinate updates to Gaussian positions, scales, and opacities, enabling related primitives to be refined jointly. In addition, we introduce \textit{Parent-Tied Density Shaping (PTDS)} to apply a time-varying affine transform to one half of each selected Gaussian while preserving the other half, producing an asymmetric footprint that retains the color and opacity of the parent. Together, RGAC and PTDS refine local structures through coordinated attribute updates across Gaussians and flexible density shaping within individual Gaussians.
DetailTune4D can be attached to different pretrained dynamic Gaussian backbones and jointly optimized with them. Extensive experiments are conducted on Obs4D across nine dynamic Gaussian backbones, evaluating both full-image reconstruction and tracked local details in novel views. Our contributions are summarized as follows:

\begin{itemize}
    \item We construct Obs4D, a benchmark for evaluating local contours and textures in dynamic scenes. By tracking selected details over time, Obs4D enables consistent local evaluation across different reconstruction methods.
    \item We propose DetailTune4D, a plug-in for pretrained dynamic Gaussian models to refine local details. RGAC coordinates attribute updates among Gaussians with similar motion, and PTDS then reshapes individual Gaussians through asymmetric deformation.
    \item Experiments across nine backbones demonstrate the effectiveness of DetailTune4D, with consistent improvements in local perceptual quality.
\end{itemize}

\section{Related Work}
\label{sec:related-work}

\textbf{Evaluation of dynamic scenes.} Prior work evaluates dynamic novel-view synthesis by comparing renderings with synchronized images from held-out viewpoints~\cite{yoon2020novel,park2021nerfies,9878989}. DynIBaR~\cite{li2023dynibar} measures errors over full images and moving regions. DyCheck~\cite{gao2022monocular} uses co-visibility masks to evaluate pixels observed in both the input and test views. MonoDyGauBench~\cite{liang2025monocular} compares monocular dynamic Gaussian models under a common protocol. Dynamic Replica~\cite{karaev2023dynamicstereo} provides synthetic stereo videos with long-range pixel trajectories in both views.

\noindent\textbf{Motion controls.} Dynamic Gaussian models optimize primitive poses frame by frame~\cite{luiten2024dynamic}, learn deformation fields~\cite{wu20244d}, or fit trajectories with polynomial and Fourier terms~\cite{lin2024gaussian}. Motion representations can link Gaussians that move together. Shape of Motion~\cite{wang2025shape} shares motion bases across Gaussians. SplineGS~\cite{yoon2025splinegs} represents trajectories with splines. SC-GS~\cite{huang2024sc} interpolates sparse control-point transformations, and MoSca~\cite{lei2025mosca} learns skinning weights to a motion scaffold. SpeeDe3DGS groups Gaussians by trajectory similarity and shares a rigid transform within each group~\cite{tu2026speede3dgs}. Our proposed RGAC uses trajectories from a pretrained backbone to coordinate residual updates to Gaussian position, scale, and opacity through shared anchors.

\noindent\textbf{Gaussian shape and refinement.} Projected Gaussian footprints determine how a model reproduces local image structure~\cite{kerbl20233d}. Localized Points Management~\cite{yang2025improving} adds, prunes and resets primitives in trained representations. AbsGS~\cite{ye2024absgs} accumulates absolute positional gradients to guide splitting, and Pixel-GS~\cite{zhang2024pixel} weights gradients by the number of pixels each Gaussian covers per view. Alternative splatting primitives include oriented Gaussian disks~\cite{huang20242d} and generalized exponential kernels with a learnable shape parameter~\cite{hamdi2024ges}. 3D-HGS~\cite{li20253d} learns a splitting plane and separate opacities for two halves with shared geometry and color. Our proposed PTDS instead applies a time-varying affine transform to one half, allowing it to deform relative to the other. The two halves project to a single asymmetric footprint with the parent's color and opacity.

\section{DetailTune4D}
\label{sec:detailtune4d}

\begin{figure*}[tp]
\centering
\includegraphics[width=\textwidth]{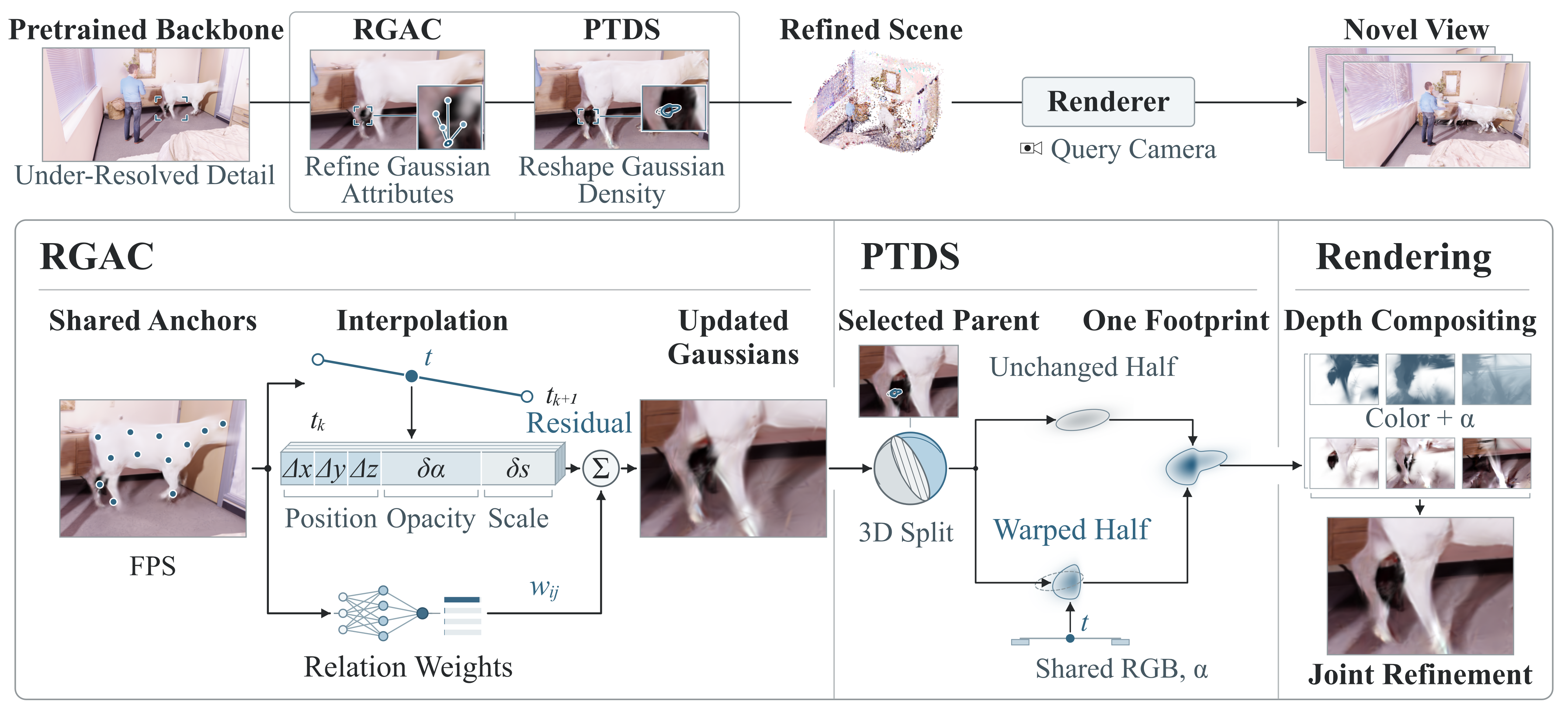}
\caption{\textbf{Local detail refinement with DetailTune4D.} Top: the plug-in refines a pretrained dynamic Gaussian model for rendering from a query camera. Bottom left: RGAC interpolates anchor corrections at the query time and uses learned relation weights to combine them into position, scale, and opacity updates for Gaussians with related motion. Bottom center: PTDS deforms one half of each selected Gaussian and combines both projected halves into one asymmetric footprint with the parent's color and opacity. Bottom right: the renderer blends overlapping footprints according to their depth and opacity. The leg examples show one GauFRe run at three stages: the pretrained backbone, RGAC refinement, and joint refinement with RGAC and PTDS.}
\label{fig:2}
\end{figure*}

\subsection{Overview}
\label{sec:refining-a-pretrained-scene}

We start with a calibrated source video and a pretrained dynamic Gaussian backbone.
RGAC coordinates position, scale, and opacity updates across Gaussians with similar motion. PTDS then reshapes density within selected Gaussians.
At time \(t\), Gaussian \(i\) has center \(\mu_i(t)\), covariance \(\Sigma_i(t) = B_i(t)\left(B_i(t)\right)^{\top}\), and opacity \(\alpha_i(t)\).
The covariance factor \(B_i(t)\) determines the size and orientation of the Gaussian, and \(c_i(t)\) denotes its color for the query camera.
We jointly refine the backbone and active modules using image losses between each source-view rendering and its corresponding training frame. At test time, we apply the learned corrections to the backbone Gaussians at time \(t\) and project them into the query view. Where projections overlap, we blend colors from front to back, using the opacity of each Gaussian to attenuate contributions from those behind it. The complete DetailTune4D pipeline is shown in \cref{fig:2}.

\subsection{Relation-guided Attribute Coordination}
\label{sec:relation-guided-attribute-coordination}

Several overlapping Gaussians can contribute to the same object outline, with their positions, scales, and opacities jointly affecting its appearance. To coordinate their refinement over time, RGAC links Gaussians with similar motion to shared anchors and learns corrections to these attributes.

To identify which Gaussians move together, we sample their 3D centers at nine evenly spaced times over the video. For each Gaussian, we compute its mean position and the offset of each sampled center from that mean. After normalizing the mean position and the offsets by the initial scene extent, we concatenate the three mean coordinates with the 27 offset components to form a 30-dimensional trajectory descriptor. Candidate anchors are the Gaussians nearest to source-video track samples back-projected using depth rendered by the backbone. We retain track samples with valid depth, sufficient accumulated opacity, and a nearby Gaussian center. We describe these checks and the normalization of the trajectory descriptors in the \textbf{supplementary material}. Farthest-point sampling in descriptor space selects 512 of the candidate Gaussians as anchors, each storing shared correction controls. For each Gaussian \(i\), the set \(\mathcal{N}_{i}\) of its four nearest anchors remains fixed during refinement while we learn the blending weights and anchor controls.

Distances in trajectory descriptor space define a normalized prior \(p_{ij}\) over these four anchors, with larger weights for closer anchors. The first 30 entries of the fixed 32-dimensional relation vector \(f_{ij}\) encode the differences between corresponding descriptor components of Gaussian \(i\) and anchor \(j\). We apply the inverse hyperbolic sine to each difference. The last two entries encode the Euclidean distance between the descriptors as \(\log(1+\text{distance})\) and the prior as \(\log p_{ij}\). A multilayer perceptron (MLP) takes \(f_{ij}\) as input and predicts a scalar correction \(r_{ij}\) to the log prior (Eq.~\ref{eq:relation-correction}). A learned scalar \(\eta\) sets the positive factor \(\tau\) that scales the log prior (Eq.~\ref{eq:prior-scaling}). The resulting blending weight \(w_{ij}\) (Eq.~\ref{eq:anchor-weights}) determines how much the correction from anchor \(j\) contributes to the attribute updates for Gaussian \(i\).
\begin{align}
r_{ij} &= 2\tanh(\operatorname{MLP}(f_{ij})),
\label{eq:relation-correction}\\
\tau &= \exp((\log 8)\tanh\eta),
\label{eq:prior-scaling}\\
w_{ij} &= \operatorname{softmax}_{j\in\mathcal{N}_i}
           \left(\tau\log p_{ij}+r_{ij}\right).
\label{eq:anchor-weights}
\end{align}
The nine trajectory samples define the descriptors used to associate Gaussians with anchors. Each anchor \(j\) learns controls at 32 evenly spaced time knots for a 3D displacement \(d_j\) and scalar log gains \(o_j\) and \(\ell_j\) for opacity and scale, respectively. We map these controls to bounded values and linearly interpolate between the two knots surrounding query time \(t\) to obtain \(d_j(t)\), \(o_j(t)\), and \(\ell_j(t)\). Gaussian \(i\)'s corrections are weighted sums of these values from its four anchors, using \(w_{ij}\) from Eq.~\ref{eq:anchor-weights}:
\begin{align}
\delta_i^\mu(t)&=\sum_{j\in\mathcal N_i} w_{ij}d_j(t),
\label{eq:position-correction}\\
\delta_i^\alpha(t)&=\sum_{j\in\mathcal N_i} w_{ij}o_j(t),
\label{eq:opacity-correction}\\
\delta_i^s(t)&=\sum_{j\in\mathcal N_i} w_{ij}\ell_j(t).
\label{eq:scale-correction}
\end{align}
Here, \(\delta_{i}^{\mu}(t)\) is a 3D position offset. The scalar log gains are \(\delta_{i}^{\alpha}(t)\) for opacity and \(\delta_{i}^{s}(t)\) for scale. Using these corrections, we compute the refined center \(\mu_i'(t)\), covariance factor \(B_i'(t)\), and opacity \(\alpha_i'(t)\) of Gaussian \(i\) as:
\begin{align}
\mu_i'(t)&=\mu_i(t)+\delta_i^\mu(t),
\label{eq:position-update}\\
B_i'(t)&=e^{\delta_i^s(t)}B_i(t),
\label{eq:scale-update}\\
\alpha_i'(t)&=\operatorname{clip}(\alpha_i(t)e^{\delta_i^\alpha(t)},0,1).
\label{eq:opacity-update}
\end{align}
The exponential terms convert the log gains into positive multipliers for scale and opacity. The same scale multiplier applies to all three principal axes of the Gaussian.

We initialize all anchor controls as zero, so RGAC initially leaves the backbone output unchanged. For each anchor, we convert a 32-pixel reference displacement in the source view to scene units using the median ratio of depth to focal length over the nine sampled times. We then constrain the resulting displacement bound to lie between \(10^{-5}\) and \(0.05\) times the initial scene extent. The bounds on the log-gain magnitudes are \(\log 4\) for opacity and \(\log 2\) for scale. RGAC adds 82,738 trainable parameters across its anchor controls, relation MLP, and scalar \(\eta\).

We normalize the anchor displacements and the log gains for opacity and scale by their respective bounds. The temporal term \(\mathcal{R}_{\mathrm{time}}\) penalizes squared second differences of each control across three consecutive time knots. The neighbor term \(\mathcal{R}_{\mathrm{neigh}}\) weights squared differences between neighboring anchor controls by trajectory similarity. The magnitude term \(\mathcal{R}_{\mathrm{mag}}\) uses the squared values of the normalized controls. For each term, we average within each control type and sum the three means. The scale \(\tau\) and the MLP correction \(r_{ij}\) adjust the log prior before softmax normalization. For each Gaussian \(i\), the relation term \(\mathcal{R}_{\mathrm{rel}}\) measures the variance of these adjustments across its four anchors, weighted by their prior probabilities \(p_{ij}\). We define the RGAC regularizer as:
\begin{equation}
\begin{aligned}
\mathcal R_{\mathrm{RGAC}}={}&0.002\mathcal R_{\mathrm{time}}+0.0002\mathcal R_{\mathrm{neigh}}\\
&+10^{-4}(\mathcal R_{\mathrm{mag}}+\mathcal R_{\mathrm{rel}}),
\end{aligned}
\label{eq:rgac-regularizer}
\end{equation}

\subsection{Parent-tied Density Shaping}
\label{sec:parent-tied-density-shaping}

RGAC adjusts the position, size, and opacity of each Gaussian while preserving its symmetry. PTDS then deforms one half of each selected parent Gaussian, preserving its color and opacity. When the backbone provides a foreground--background partition, we select parents from its foreground Gaussians. Otherwise, we project Gaussian centers into sampled source frames and retain a Gaussian if its center falls within a foreground mask in at least one sampled frame.

For a selected parent, \(\mu\), \(B\), and \(\alpha\) are its center, covariance factor, and opacity after the RGAC update at query time \(t\).  We describe its density in normalized local coordinates \(z \sim \mathcal{N}\left( 0,I_{3} \right)\), where \(I_{3}\) is the 3D identity matrix. We map \(z\) to world coordinates as \(x = \mu + Bz\). The plane \(n^{\top}z = 0\) divides the Gaussian into two halves, with unit normal \(n = Qe\), fixed local axis \(e\), and learned rotation \(Q\).

In local coordinates, PTDS applies a time-varying affine transformation to points on the positive side of the splitting plane. The linear part is \(A(t) = QL(t)\), where \(Q\) is the rotation used to define the plane normal and \(L(t)\) is a lower triangular matrix with positive diagonal entries. A learned 3D shift control \(g(t)\) determines the bounded translation \(u(t) = 2Q\tanh g(t)\). Points in the other half follow the parent mapping. Using the parent center \(\mu\) and covariance factor \(B\), we express the world-space position \(x_t(z)\) of a local point \(z\) from either half as:
\begin{equation}
x_t(z)=\begin{cases}
\mu+Bz,&n^\top z\leq0,\\
\mu+B\big(A(t)z+u(t)\big),&n^\top z>0.
\end{cases}
\label{eq:ptds-deformation}
\end{equation}
Each selected parent stores six affine controls and three shift controls at each of 32 time knots. At query time \(t\), we linearly interpolate these raw controls between adjacent knots, then construct \(L(t)\) and \(u(t)\). For each parent, we learn a single three-component rotation vector that defines \(Q\) for all 32 time knots. Its direction specifies the rotation axis in local coordinates, and its magnitude gives the rotation angle in radians. PTDS therefore adds \(32 \times 9 + 3 = 291\) parameters per selected parent.

The raw PTDS parameters consist of the rotation vectors \(\theta_Q\) of the selected parents and the affine controls \(\theta_L\) and shift controls \(\theta_g\) stored at each time knot. We use the mean squared parameter value within each group to define the PTDS regularizer as:
\begin{equation}
\begin{aligned}
\mathcal R_{\mathrm{PTDS}}={}&10^{-4}\big[\operatorname{mean}(\theta_Q^2)\\
&+\operatorname{mean}(\theta_L^2)+\operatorname{mean}(\theta_g^2)\big].
\end{aligned}
\label{eq:ptds-regularizer}
\end{equation}

We first compute the full Gaussian projections under the unchanged and transformed mappings, indexed by \(b=0\) and \(b=1\), respectively. At pixel \(y\), \(G_{b}(y)\) and \(C_{b}\) denote the full Gaussian kernel and covariance associated with branch \(b\) in the image plane.

A full Gaussian kernel includes contributions from both sides of the splitting plane. We weight each projected kernel at pixel \(y\) by the fraction that comes from its assigned half-space. For points that project to \(y\) under mapping \(b\), we define \(h_b(y)\) as the mean of the signed local coordinate \(n^{\top}z\) divided by its standard deviation. Let \(\Phi\) denote the standard normal cumulative distribution function. The half-space fraction is \(\Phi(-h_0(y))\) for the unchanged half and \(\Phi(h_1(y))\) for the transformed half. We denote the combined parent footprint at pixel \(y\) by \(\rho(y)\) and compute it as:
\begin{equation}
\begin{aligned}
\rho(y) = & G_{0}(y)\Phi( - h_{0}(y)) \\
 & + \sqrt{\det (C_{0})/\det (C_{1})}\, G_{1}(y)\Phi(h_{1}(y)).
\end{aligned}
\label{eq:ptds-footprint}
\end{equation}
The square-root determinant ratio rescales the contribution of the transformed half to account for the change in projected area. Both halves share the color and opacity of the parent Gaussian. For each parent, we compute the mean of the combined 3D density after deformation and use its camera-space depth to sort the footprints from front to back. At pixel \(y\), we blend the color of each parent once in this order using opacity \(\operatorname{clip}\left(\alpha\rho(y),0,1\right)\).

\subsection{Training Objective and Optimization}
\label{sec:training-objective-and-optimization}

We supervise the attribute corrections of RGAC and the asymmetric deformations of PTDS by comparing source-view renderings of the refined Gaussians with the corresponding frames of the original monocular video. For the first 14,336 updates, we jointly optimize the pretrained backbone and RGAC. We then activate PTDS and train all three components for another 5,120 updates, retaining the optimizer states of the backbone and RGAC.

Using the module regularizers defined in Eqs.~\ref{eq:rgac-regularizer} and \ref{eq:ptds-regularizer}, we present the final training objective as:
\begin{equation}
\begin{aligned}
\mathcal L={}&\mathcal L_{\mathrm{photo}}+\mathcal R_{\mathrm{backbone}}\\
&+0.1(\mathcal L_{\mathrm{temp}}+\mathcal L_{\mathrm{global}}+\mathcal L_{\mathrm{crop}})\\
&+\mathcal R_{\mathrm{RGAC}}+\mathcal R_{\mathrm{PTDS}}.
\end{aligned}
\label{eq:training-objective}
\end{equation}

The photometric loss \(\mathcal{L}_{\mathrm{photo}}\) is composed of \(L_1\) and SSIM reconstruction terms. The term \(\mathcal{R}_{\mathrm{backbone}}\) retains the structural penalties specified for each backbone. For each source frame, we compute the pixelwise RGB residual between the rendered and observed images. The temporal loss \(\mathcal{L}_{\mathrm{temp}}\) penalizes changes in this residual between adjacent source frames. The frozen LPIPS-Alex network~\cite{zhang2018unreasonable} compares each rendering with the corresponding observed frame, using the full images for \(\mathcal{L}_{\mathrm{global}}\) and matching foreground crops for \(\mathcal{L}_{\mathrm{crop}}\).

\section{Obs4D Benchmark with Local Details}
\label{sec:evaluating-local-detail-with-obs4d}

\begin{figure*}[tp]
\centering
\includegraphics[width=\textwidth]{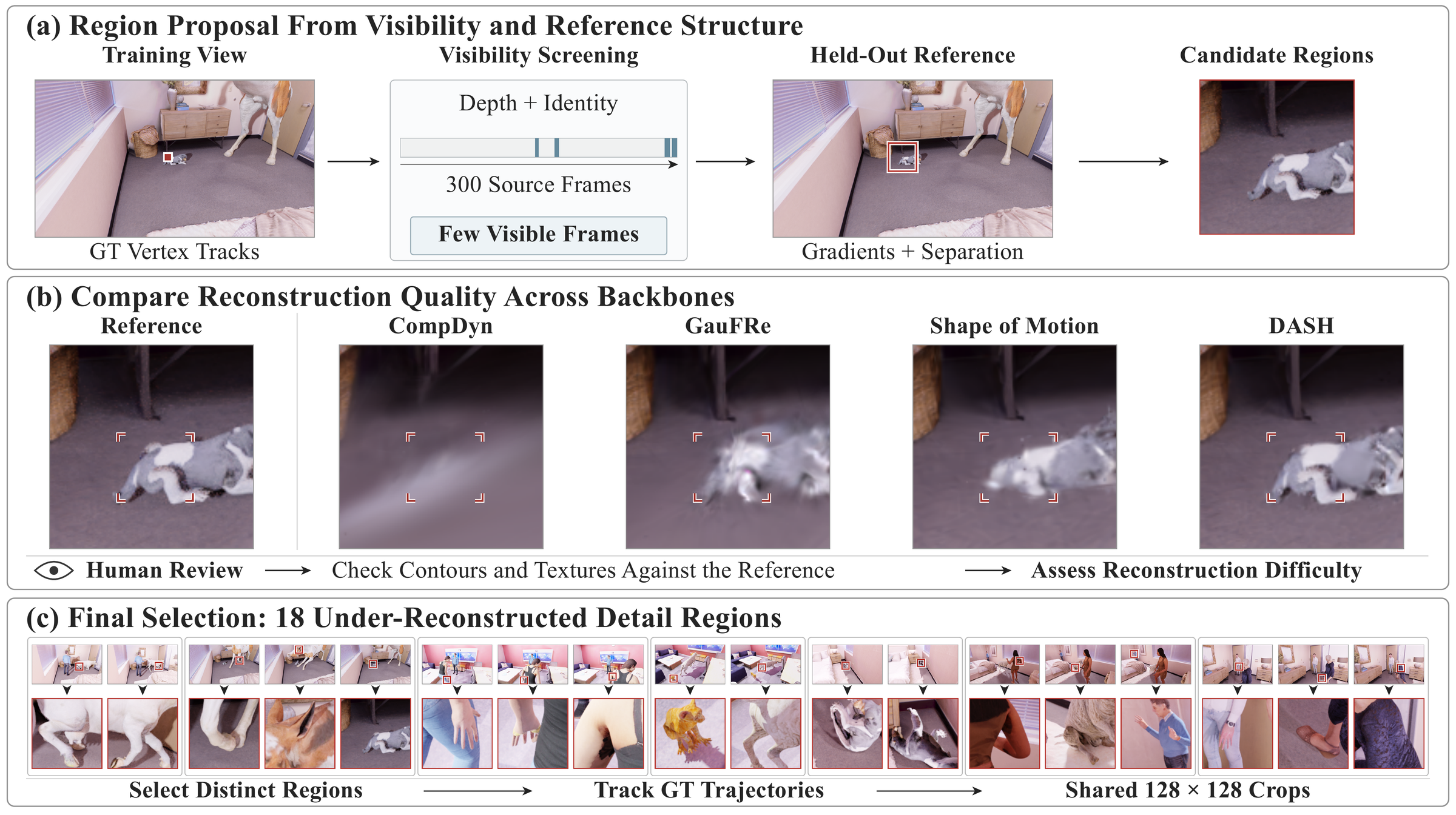}
\caption{\textbf{Constructing Obs4D for local detail evaluation.} (a) We first identify surface points that are visible in few source frames, then use reference-image gradients to select candidate regions, keeping regions on the same object spatially separated. (b) We compare reference crops with multiple backbone renderings to identify details that are clear in the reference but blurred or missing in at least one reconstruction. (c) The final set contains 18 Under-Reconstructed Detail Regions across seven Dynamic Replica scenes. Each boxed group shows regions from one scene at their respective confirmation frames. Surface trajectories define shared 128 \ensuremath{\times} 128 crops for evaluating the same moving detail across methods.}
\label{fig:3}
\end{figure*}

\subsection{Selecting Under-reconstructed Detail Regions}
\label{sec:selecting-under-reconstructed-detail-regions}

Obs4D evaluates how faithfully monocular dynamic reconstructions preserve local contours and textures in novel views. We use seven synthetic sequences from Dynamic Replica~\cite{karaev2023dynamicstereo}, each containing 300 synchronized stereo pairs at a resolution of \(1280 \times 720\) pixels. One of the two calibrated cameras supplies the monocular training video, and the other provides reference images. Persistent mesh-vertex identities allow us to follow the same surface detail across these reference images as the object moves.

We target surface points visible in few source frames because the surrounding contours and textures may be harder to reconstruct. We project the mesh trajectories into the source view and check depth and object identity to assess visibility. We then inspect the candidate points at sampled frames throughout each sequence. We retain a point if, in at least one sampled frame, it appears in both views, projects unambiguously, and allows a complete crop within the held-out image. We use strong local gradients in the reference image to select candidate regions around the retained points, as illustrated in \cref{fig:3}a.

To identify details that are difficult to reconstruct, we compare each reference crop with the corresponding crops rendered by multiple backbones from the same viewpoint at the same time, as shown in \cref{fig:3}b. We retain contours or textures that are clear in the reference but blurred or missing in at least one rendering. After excluding ambiguous targets and duplicate regions, we obtain 18 Under-Reconstructed Detail Regions shown in \cref{fig:3}c, including limb contours, fingers, and fabric patterns. For each region, we follow the selected surface point through all 300 frames of the held-out view. In each eligible frame, we center a window on the projected point and use the same crop coordinates to compare each rendering with the reference image.

\subsection{Cropping and Evaluation}
\label{sec:cropping-and-evaluation}

For each selected surface point, we check all 300 frames of the held-out view. A frame qualifies if the point is visible, the pixel correspondence is unambiguous, and the crop lies entirely inside the image. In each qualifying frame, we round the projected coordinates \((u,v)\) to the nearest pixel center \((x,y) = \left(\lfloor u + 0.5\rfloor, \lfloor v + 0.5\rfloor\right)\). At native resolution, the \(128 \times 128\) window spans \([x - 64, x + 64) \times [y - 64, y + 64)\). We apply the same crop coordinates to the reference image and all renderings of that frame. This procedure yields 298 valid crop windows across the seven scenes.

Obs4D evaluates full-image and local reconstruction quality using PSNR, SSIM, and LPIPS-VGG~\cite{zhang2018unreasonable}. Full-image evaluation compares each rendered frame with the synchronized reference image from the held-out camera. For local evaluation, we compute the same metrics on the rendered and reference crops from each tracked window.

\section{Experiments}
\label{sec:experiments}

\subsection{Experimental Setup}
\label{sec:experimental-setup}

We evaluate nine pretrained dynamic Gaussian backbones on all seven Obs4D scenes, comparing the reconstruction quality of each backbone with and without DetailTune4D. The backbones are Shape of Motion~\cite{wang2025shape}, GauFRe~\cite{liang2025gaufre}, SplineGS~\cite{yoon2025splinegs}, CompDyn~\cite{katsumata2024compact}, DASH~\cite{chen2025dash}, Swift4D~\cite{ICLR2025_17bae482}, DeGauss~\cite{wang2025degauss}, MOSAIC-GS~\cite{Morkva_2026_CVPR}, and E-D3DGS~\cite{bae2024per}.

We evaluate full-image reconstruction on all 300 held-out frames per scene. For local evaluation, we use the 298 tracked windows defined in \cref{sec:cropping-and-evaluation} across the seven scenes. Both configurations use the same reference frames and crop coordinates. We compute PSNR, SSIM, and LPIPS-VGG~\cite{zhang2018unreasonable} separately for each frame or crop.

We compute scene scores for each backbone and configuration. For each metric, the full-image score is the mean over all frames in the scene. For local evaluation, we average the valid crop scores over time within each Under-Reconstructed Detail Region, then average the region scores within the scene. We report the mean across scenes for each backbone and an overall mean across the nine backbones.

For each backbone and scene, the Native and +DetailTune4D runs start from the same pretrained checkpoint and use the original monocular video for 19,456 additional updates. Native follows the original backbone-only training procedure, while +DetailTune4D jointly updates backbone and plug-in parameters. Using the final checkpoint from each run, we report local-detail results in \cref{tab:1} and full-image results in \cref{tab:2}. Per-scene results for each backbone are provided in the supplementary material.

\subsection{Local Detail Reconstruction}
\label{sec:local-detail-reconstruction}

On the tracked local crops, DetailTune4D increases mean PSNR by 1.03~dB and reduces mean LPIPS-VGG by 0.0533, a 12.4\% reduction relative to Native. All nine backbones in \cref{tab:1} show lower local LPIPS-VGG when scores are averaged over the seven scenes. The relative reductions are 15.4\% for GauFRe and 13.7\% for CompDyn.

\begin{table*}[tp]
\centering
\caption{Tracked local detail on Obs4D. Each cell reports Native / +DetailTune4D; bold marks the better value within each pair. n means the number of completed/total scene pairs for each backbone; the final row gives the total across backbones. Each backbone uses the same scenes for both runs. The final row shows the average of the backbones within each scene by giving the seven scenes equal weight.}
\label{tab:1}
\small
\setlength{\tabcolsep}{4pt}
\begin{tabular*}{\textwidth}{@{\extracolsep{\fill}}lcccc@{}}
\toprule
\textbf{Backbone} & \textbf{n} & \textbf{PSNR \ensuremath{\uparrow}} & \textbf{SSIM \ensuremath{\uparrow}} & \textbf{LPIPS-VGG \ensuremath{\downarrow}} \\
\midrule
Shape of Motion~\cite{wang2025shape} & 7/7 & 19.10 / \textbf{21.69} & 0.6334 / \textbf{0.6774} & 0.4008 / \textbf{0.3083} \\
GauFRe~\cite{liang2025gaufre} & 7/7 & 17.97 / \textbf{19.20} & 0.6033 / \textbf{0.6059} & 0.4684 / \textbf{0.3964} \\
SplineGS~\cite{yoon2025splinegs} & 7/7 & \textbf{15.58} / 15.52 & \textbf{0.4863} / 0.4590 & 0.5191 / \textbf{0.4851} \\
CompDyn~\cite{katsumata2024compact} & 7/7 & 16.32 / \textbf{17.81} & 0.5448 / \textbf{0.5601} & 0.4929 / \textbf{0.4254} \\
DASH~\cite{chen2025dash} & 7/7 & 19.77 / \textbf{19.80} & \textbf{0.6202} / 0.6140 & 0.3927 / \textbf{0.3492} \\
Swift4D~\cite{ICLR2025_17bae482} & 7/7 & \textbf{20.59} / 20.58 & \textbf{0.6702} / 0.6618 & 0.3501 / \textbf{0.3240} \\
DeGauss~\cite{wang2025degauss} & 7/7 & 17.03 / \textbf{18.42} & \textbf{0.5962} / 0.5949 & 0.4415 / \textbf{0.3852} \\
MOSAIC-GS~\cite{Morkva_2026_CVPR} & 7/7 & 19.11 / \textbf{21.08} & 0.6323 / \textbf{0.6462} & 0.3580 / \textbf{0.3354} \\
E-D3DGS~\cite{bae2024per} & 7/7 & 18.94 / \textbf{19.64} & 0.5942 / \textbf{0.6088} & 0.4381 / \textbf{0.3726} \\
\midrule
\textbf{Scene-balanced mean} & \textbf{63/63} & 18.27 / \textbf{19.30} & 0.5978 / \textbf{0.6031} & 0.4291 / \textbf{0.3757} \\
\bottomrule
\end{tabular*}
\end{table*}

\begin{table*}[tp]
\centering
\caption{Full-image quality on Obs4D. Values are Native / +DetailTune4D, with the better value in bold. n and the averaging rules follow \cref{tab:1}. PSNR is in dB; higher PSNR and SSIM and lower LPIPS-VGG indicate better reconstruction.}
\label{tab:2}
\small
\setlength{\tabcolsep}{4pt}
\begin{tabular*}{\textwidth}{@{\extracolsep{\fill}}lcccc@{}}
\toprule
\textbf{Backbone} & \textbf{n} & \textbf{PSNR \ensuremath{\uparrow}} & \textbf{SSIM \ensuremath{\uparrow}} & \textbf{LPIPS-VGG \ensuremath{\downarrow}} \\
\midrule
Shape of Motion~\cite{wang2025shape} & 7/7 & 27.46 / \textbf{29.44} & 0.9322 / \textbf{0.9332} & 0.2199 / \textbf{0.2094} \\
GauFRe~\cite{liang2025gaufre} & 7/7 & 28.03 / \textbf{28.64} & \textbf{0.9347} / 0.9338 & 0.2208 / \textbf{0.2083} \\
SplineGS~\cite{yoon2025splinegs} & 7/7 & \textbf{20.82} / 20.81 & \textbf{0.8036} / 0.7992 & 0.3686 / \textbf{0.3638} \\
CompDyn~\cite{katsumata2024compact} & 7/7 & 24.13 / \textbf{24.97} & \textbf{0.8907} / 0.8902 & 0.2782 / \textbf{0.2633} \\
DASH~\cite{chen2025dash} & 7/7 & 28.50 / \textbf{28.55} & 0.9392 / \textbf{0.9393} & 0.1785 / \textbf{0.1686} \\
Swift4D~\cite{ICLR2025_17bae482} & 7/7 & \textbf{29.24} / 29.22 & \textbf{0.9435} / 0.9422 & 0.1722 / \textbf{0.1666} \\
DeGauss~\cite{wang2025degauss} & 7/7 & 26.49 / \textbf{27.03} & \textbf{0.9353} / 0.9350 & 0.1938 / \textbf{0.1848} \\
MOSAIC-GS~\cite{Morkva_2026_CVPR} & 7/7 & 29.05 / \textbf{30.53} & \textbf{0.9496} / 0.9408 & \textbf{0.1639} / 0.1926 \\
E-D3DGS~\cite{bae2024per} & 7/7 & 27.32 / \textbf{27.47} & 0.8992 / \textbf{0.8996} & 0.2174 / \textbf{0.2030} \\
\midrule
\textbf{Scene-balanced mean} & \textbf{63/63} & 26.78 / \textbf{27.41} & \textbf{0.9142} / 0.9126 & 0.2237 / \textbf{0.2178} \\
\bottomrule
\end{tabular*}
\end{table*}

In \cref{fig:1}, DetailTune4D sharpens the hind-leg contour of the sheep and the facial profile against the blinds. Across four backbones~\cite{wang2025shape,Morkva_2026_CVPR,katsumata2024compact,liang2025gaufre}, refined crops in \cref{fig:4} show clearer boundaries and finer detail than Native crops.

\subsection{Full-Image Reconstruction}
\label{sec:full-image-reconstruction}

We also evaluate reconstruction quality over complete held-out frames. \cref{tab:2} shows that DetailTune4D increases mean full-image PSNR by 0.62~dB and lowers mean LPIPS-VGG by 0.0059, a 2.6\% reduction relative to Native. Averaged over the seven Obs4D scenes, PSNR improves for seven of the nine backbones, with gains of 1.98~dB for Shape of Motion, 1.48~dB for MOSAIC-GS, and 0.84~dB for CompDyn. LPIPS-VGG decreases for eight backbones. The reductions reach 5.7\% for GauFRe and 6.7\% for E-D3DGS, both more than twice the overall relative reduction.

\subsection{Ablation Study}
\label{sec:ablation-study}

We compare the Backbone-only, RGAC, PTDS, and RGAC + PTDS variants to assess module contributions. We evaluate CompDyn and GauFRe on all seven Obs4D scenes using the same three refinement seeds across variants. For each backbone, scene, and seed, the variants start from the same pretrained checkpoint and use the same source-frame sequence and image losses for 19,456 updates. Backbone-only uses the refinement objective in Eq.~\ref{eq:training-objective} with both modules disabled. When included, RGAC is active from the first update and PTDS for the final 5,120 updates.

\begingroup
\setlength{\parskip}{0pt}
In \cref{tab:3}, RGAC + PTDS achieves the highest mean local PSNR and lowest mean local LPIPS-VGG for both backbones. Relative to Backbone-only, local PSNR increases by 1.437~dB for CompDyn and 1.609~dB for GauFRe, with corresponding LPIPS-VGG reductions of 12.1\% and 14.1\%. On full images, both backbones also show lower LPIPS-VGG, with PSNR gains of 0.820~dB for CompDyn and 0.844~dB for GauFRe.
\par\endgroup

\twocolumn[{%
\begin{minipage}{\textwidth}
    \centering
    \captionsetup{type=figure}
    \includegraphics[width=0.8\linewidth]{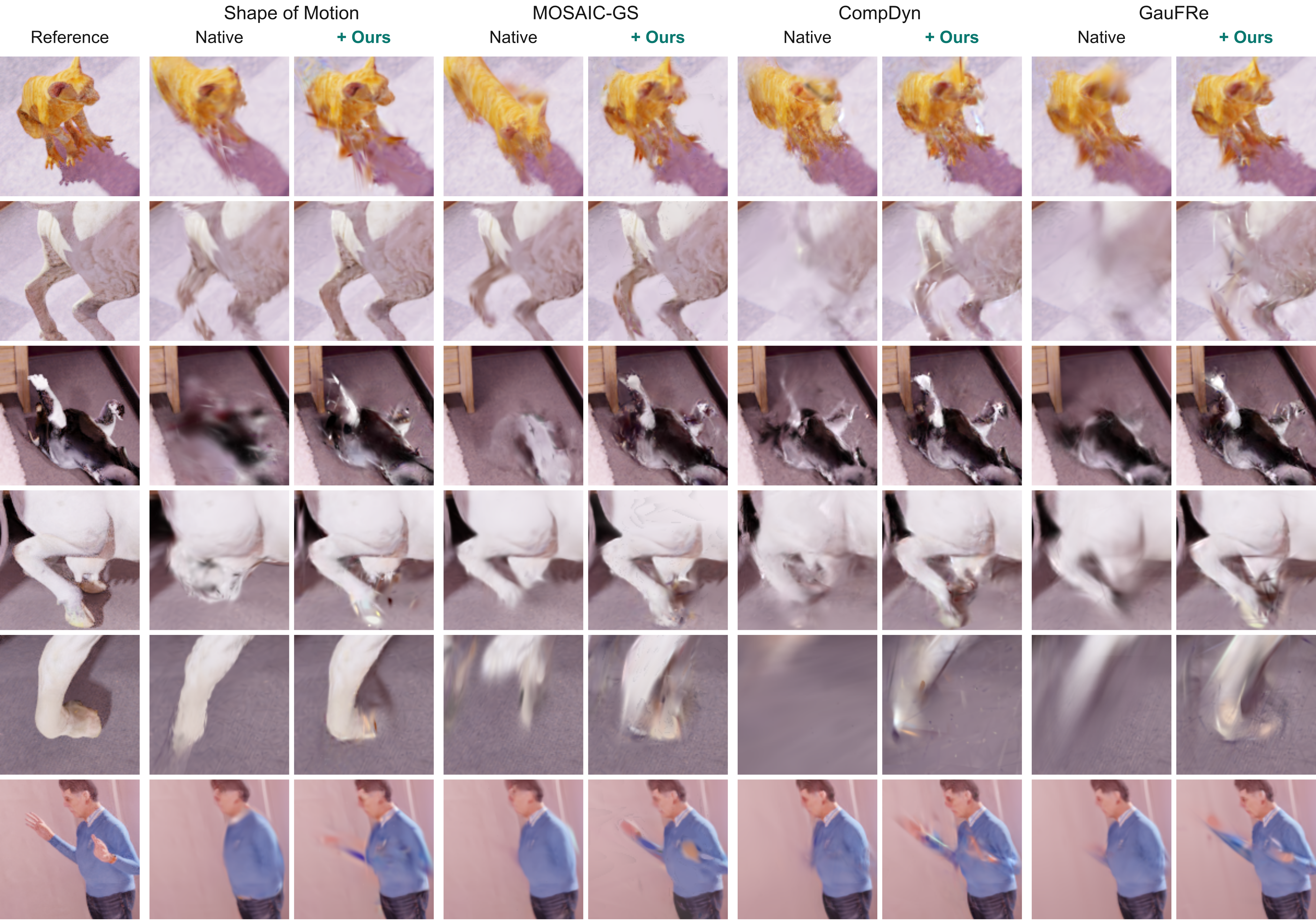}
    \caption{\textbf{Qualitative comparisons on tracked local regions in Obs4D.} Each row shows one tracked local region at a single time in the held-out view, with the same crop coordinates and magnification for the reference image and all renderings. The reference crop appears first, followed by paired renderings for Shape of Motion~\cite{wang2025shape}, MOSAIC-GS~\cite{Morkva_2026_CVPR}, CompDyn~\cite{katsumata2024compact}, and GauFRe~\cite{liang2025gaufre}. In each pair, \emph{Native} shows the rendering after continued training of the backbone alone using its original training procedure. The adjacent \emph{+ Ours} column shows the corresponding rendering after joint refinement with DetailTune4D. The refined crops more closely reproduce the object contours and surface details visible in the reference.}
\label{fig:4}
\end{minipage}
\par\smallskip
\begin{minipage}{\textwidth}
    \centering
    \captionsetup{type=table}
    \caption{Module ablations on Obs4D. For each backbone and configuration,
we run refinement three times per scene, using a different random seed
for each run. We compute PSNR (dB) and LPIPS-VGG on all 300 held-out
frames per scene and on 298 local crops from 18 tracked regions across
the seven scenes. For each seed, we average the seven scene scores with
equal weight. Entries report the mean $\pm$ sample standard deviation
of these three averages. Bold marks the best mean for each metric
within each backbone.}
\label{tab:3}
\small
\setlength{\tabcolsep}{4pt}
\begin{tabular*}{\textwidth}{@{\extracolsep{\fill}}clcccc@{}}
\toprule
\multirow{2}{*}[-0.5ex]{\textbf{Backbone}}
  & \multicolumn{1}{c}{\multirow{2}{*}[-0.5ex]{\textbf{Configuration}}}
  & \multicolumn{2}{c}{\textbf{Full image}}
  & \multicolumn{2}{c}{\textbf{Local detail}} \\
\cmidrule(lr){3-4}\cmidrule(lr){5-6}
& & \textbf{PSNR}~$\uparrow$ & \textbf{LPIPS-VGG}~$\downarrow$
  & \textbf{PSNR}~$\uparrow$ & \textbf{LPIPS-VGG}~$\downarrow$ \\
\midrule
\multirow{4}{*}{CompDyn~\cite{katsumata2024compact}} & Backbone-only
  & $24.147 \pm 0.004$ & $0.27615 \pm 0.00011$
  & $16.322 \pm 0.013$ & $0.48371 \pm 0.00050$ \\
& RGAC
  & $24.903 \pm 0.006$ & $0.26786 \pm 0.00012$
  & $17.185 \pm 0.039$ & $0.45717 \pm 0.00093$ \\
& PTDS
  & $24.575 \pm 0.004$ & $0.27103 \pm 0.00016$
  & $17.223 \pm 0.014$ & $0.44894 \pm 0.00079$ \\
& RGAC + PTDS
  & $\mathbf{24.967 \pm 0.001}$ & $\mathbf{0.26339 \pm 0.00011}$
  & $\mathbf{17.759 \pm 0.044}$ & $\mathbf{0.42532 \pm 0.00108}$ \\
\midrule
\multirow{4}{*}{GauFRe~\cite{liang2025gaufre}} & Backbone-only
  & $27.796 \pm 0.009$ & $0.22053 \pm 0.00007$
  & $17.586 \pm 0.035$ & $0.46103 \pm 0.00028$ \\
& RGAC
  & $28.352 \pm 0.004$ & $0.21619 \pm 0.00003$
  & $18.364 \pm 0.017$ & $0.43674 \pm 0.00121$ \\
& PTDS
  & $28.433 \pm 0.003$ & $0.21100 \pm 0.00012$
  & $18.833 \pm 0.029$ & $0.41194 \pm 0.00088$ \\
& RGAC + PTDS
  & $\mathbf{28.641 \pm 0.001}$ & $\mathbf{0.20837 \pm 0.00011}$
  & $\mathbf{19.195 \pm 0.004}$ & $\mathbf{0.39591 \pm 0.00051}$ \\
\bottomrule
\end{tabular*}
\end{minipage}
\par\medskip
}]

\section{Conclusion}
\label{sec:conclusion}

DetailTune4D refines local contours and textures through joint training with each pretrained dynamic Gaussian backbone on its original monocular video. RGAC coordinates position, scale, and opacity updates among Gaussians with similar backbone trajectories. PTDS then forms asymmetric footprints by applying a time-varying affine transform to one half of each selected Gaussian. Obs4D enables comparisons across 4D representations and training strategies using matched crops that follow the same surface points in novel-view renderings and references. Across nine backbones, DetailTune4D raises mean PSNR by 1.03~dB and reduces mean LPIPS-VGG by 12.4\% for tracked local evaluation, without sacrificing global performance. 

\clearpage
\section*{LLM Usage Statement}
During the preparation of this manuscript, general-purpose Large Language Models (ChatGPT 6 astra) were used exclusively to assist in editing and refining author-produced content. Specifically, their usage was restricted to improving the grammatical accuracy, clarity, and readability of the text drafted by the authors, as well as assisting in debugging and refactoring author-written experimental scripts. No LLMs or other generative AI tools were employed for research ideation, methodological design, dataset construction, or experimental analysis. All scientific claims, citations, equations, and empirical results were independently conceived, verified, and validated by the authors. The authors take full responsibility for all content in this submission.

\par
{
    \small
    \bibliographystyle{ieeenat_fullname}
    \bibliography{main}

@inproceedings{chen2025dash,
  title={Dash: 4d hash encoding with self-supervised decomposition for real-time dynamic scene rendering},
  author={Chen, Jie and Hu, Zhangchi and Wu, Peixi and Zhu, Huyue and Li, Hebei and Sun, Xiaoyan},
  booktitle={ICCV},
  pages={26349--26359},
  year={2025},
  organization={IEEE}
}

@inproceedings{gao2022monocular,
  title={Monocular dynamic view synthesis: A reality check},
  author={Gao, Hang and Li, Ruilong and Tulsiani, Shubham and Russell, Bryan and Kanazawa, Angjoo},
  booktitle={NIPS},
  volume={35},
  pages={33768--33780},
  year={2022}
}

@inproceedings{huang2024sc,
  title={Sc-gs: Sparse-controlled gaussian splatting for editable dynamic scenes},
  author={Huang, Yi-Hua and Sun, Yang-Tian and Yang, Ziyi and Lyu, Xiaoyang and Cao, Yan-Pei and Qi, Xiaojuan},
  booktitle={CVPR},
  pages={4220--4230},
  year={2024},
  organization={IEEE}
}

@inproceedings{karaev2023dynamicstereo,
  title={Dynamicstereo: Consistent dynamic depth from stereo videos},
  author={Karaev, Nikita and Rocco, Ignacio and Graham, Benjamin and Neverova, Natalia and Vedaldi, Andrea and Rupprecht, Christian},
  booktitle={CVPR},
  pages={13229--13239},
  year={2023},
  organization={IEEE}
}

@inproceedings{katsumata2024compact,
  title={A compact dynamic 3d gaussian representation for real-time dynamic view synthesis},
  author={Katsumata, Kai and Vo, Duc Minh and Nakayama, Hideki},
  booktitle={ECCV},
  pages={394--412},
  year={2024},
  organization={Springer}
}

@article{kerbl20233d,
  title={3d gaussian splatting for real-time radiance field rendering.},
  author={Kerbl, Bernhard and Kopanas, Georgios and Leimk{\"u}hler, Thomas and Drettakis, George},
  journal = {ACM Trans. Graph.},
volume  = {42},
number  = {4},
  year={2023}
}

@inproceedings{lei2025mosca,
  title={Mosca: Dynamic gaussian fusion from casual videos via 4d motion scaffolds},
  author={Lei, Jiahui and Weng, Yijia and Harley, Adam W and Guibas, Leonidas and Daniilidis, Kostas},
  booktitle={CVPR},
  pages={6165--6177},
  year={2025},
  organization={IEEE}
}

@inproceedings{li20253d,
  title={3d-hgs: 3d half-gaussian splatting},
  author={Li, Haolin and Liu, Jinyang and Sznaier, Mario and Camps, Octavia},
  booktitle={CVPR},
  pages={10996--11005},
  year={2025},
  organization={IEEE}
}

@inproceedings{li2023dynibar,
  title={Dynibar: Neural dynamic image-based rendering},
  author={Li, Zhengqi and Wang, Qianqian and Cole, Forrester and Tucker, Richard and Snavely, Noah},
  booktitle={CVPR},
  pages={4273--4284},
  year={2023},
  organization={IEEE}
}

@inproceedings{liang2025gaufre,
  title={Gaufre: Gaussian deformation fields for real-time dynamic novel view synthesis},
  author={Liang, Yiqing and Khan, Numair and Li, Zhengqin and Nguyen-Phuoc, Thu H and Lanman, Douglas and Tompkin, James and Xiao, Lei},
  booktitle={WACV},
  pages={2642--2652},
  year={2025}
}

@article{liang2025monocular,
	title={Monocular Dynamic Gaussian Splatting: Fast, Brittle, and Scene Complexity Rules},
	author={Yiqing Liang and Mikhail Okunev and Mikaela Angelina Uy and Runfeng Li and Leonidas Guibas and James Tompkin and Adam W Harley},
	journal={TMLR},
	issn={2835-8856},
	year={2025},
	url={https://openreview.net/forum?id=fzmw8Joug4},
	note={Survey Certification}
	}

@inproceedings{lin2024gaussian,
  title={Gaussian-flow: 4d reconstruction with dynamic 3d gaussian particle},
  author={Lin, Youtian and Dai, Zuozhuo and Zhu, Siyu and Yao, Yao},
  booktitle={CVPR},
  pages={21136--21145},
  year={2024},
  organization={IEEE}
}

@InProceedings{Morkva_2026_CVPR,
    author    = {Morkva, Svitlana and Patil, Vaishakh and Tonioni, Alessio and Oechsle, Michael and Wilder-Smith, Maximum and Hutter, Marco},
    title     = {MOSAIC-GS: Monocular Scene Reconstruction via Advanced Initialization for Complex Dynamic Environments},
    booktitle = {CVPR},
    month     = {June},
    year      = {2026},
    pages     = {1167-1176}
}

@inproceedings{bae2024per,
  title={Per-gaussian embedding-based deformation for deformable 3d gaussian splatting},
  author={Bae, Jeongmin and Kim, Seoha and Yun, Youngsik and Lee, Hahyun and Bang, Gun and Uh, Youngjung},
  booktitle={ECCV},
  pages={321--335},
  year={2024},
  organization={Springer}
}

@inproceedings{wang2025shape,
  title={Shape of motion: 4d reconstruction from a single video},
  author={Wang, Qianqian and Ye, Vickie and Gao, Hang and Zeng, Weijia and Austin, Jake and Li, Zhengqi and Kanazawa, Angjoo},
  booktitle={ICCV},
  pages={9660--9672},
  year={2025},
  organization={IEEE}
}

@inproceedings{wang2025degauss,
  title={Degauss: Dynamic-static decomposition with gaussian splatting for distractor-free 3d reconstruction},
  author={Wang, Rui and Lohmeyer, Quentin and Meboldt, Mirko and Tang, Siyu},
  booktitle={ICCV},
  pages={6294--6303},
  year={2025},
  organization={IEEE}
}

@inproceedings{ICLR2025_17bae482,
 author = {Wu, Jiahao and Peng, Rui and Wang, Zhiyan and Xiao, Lu and Tang, Luyang and Yan, Jinbo and Xiong, Kaiqiang and Wang, Ronggang},
 booktitle = {ICLR},
 editor = {Y. Yue and A. Garg and N. Peng and F. Sha and R. Yu},
 pages = {8276--8293},
 title = {Swift4D: Adaptive divide-and-conquer Gaussian Splatting for compact and efficient reconstruction of dynamic scene},
 url = {https://proceedings.iclr.cc/paper_files/paper/2025/file/17bae482066287ce54814514cf12f248-Paper-Conference.pdf},
 volume = {2025},
 year = {2025}
}

@inproceedings{yang2025improving,
  title={Improving Gaussian splatting with localized points management},
  author={Yang, Haosen and Zhang, Chenhao and Wang, Wenqing and Volino, Marco and Hilton, Adrian and Zhang, Li and Zhu, Xiatian},
  booktitle={CVPR},
  pages={21696--21705},
  year={2025},
  organization={IEEE}
}

@inproceedings{yoon2025splinegs,
  title={SplineGS: learning smooth trajectories in Gaussian splatting for dynamic scene reconstruction},
  author={Yoon, Jihwan and Han, Sangbeom and Oh, Jaeseok and Lee, Minsik},
  booktitle={ICLR},
  volume={2025},
  pages={42886--42903},
  year={2025}
}

@inproceedings{zhang2018unreasonable,
  title={The unreasonable effectiveness of deep features as a perceptual metric},
  author={Zhang, Richard and Isola, Phillip and Efros, Alexei A and Shechtman, Eli and Wang, Oliver},
  booktitle={CVPR},
  pages={586--595},
  year={2018},
  organization={IEEE}
}

@inproceedings{yoon2020novel,
  title={Novel view synthesis of dynamic scenes with globally coherent depths from a monocular camera},
  author={Yoon, Jae Shin and Kim, Kihwan and Gallo, Orazio and Park, Hyun Soo and Kautz, Jan},
  booktitle={CVPR},
  pages={5335--5344},
  year={2020},
  organization={IEEE}
}

@inproceedings{park2021nerfies,
  title={Nerfies: Deformable neural radiance fields},
  author={Park, Keunhong and Sinha, Utkarsh and Barron, Jonathan T and Bouaziz, Sofien and Goldman, Dan B and Seitz, Steven M and Martin-Brualla, Ricardo},
  booktitle={ICCV},
  pages={5845--5854},
  year={2021},
  organization={IEEE}
}

@INPROCEEDINGS{9878989,
  author={Li, Tianye and Slavcheva, Mira and Zollhoefer, Michael and Green, Simon and Lassner, Christoph and Kim, Changil and Schmidt, Tanner and Lovegrove, Steven and Goesele, Michael and Newcombe, Richard and Lv, Zhaoyang},
  booktitle={CVPR}, 
  title={Neural 3D Video Synthesis from Multi-view Video}, 
  year={2022},
  volume={},
  number={},
  pages={5511-5521},
  doi={10.1109/CVPR52688.2022.00544}}

@inproceedings{luiten2024dynamic,
  title={Dynamic 3d gaussians: Tracking by persistent dynamic view synthesis},
  author={Luiten, Jonathon and Kopanas, Georgios and Leibe, Bastian and Ramanan, Deva},
  booktitle={3DV},
  pages={800--809},
  year={2024},
  organization={IEEE}
}

@inproceedings{wu20244d,
  title={4d gaussian splatting for real-time dynamic scene rendering},
  author={Wu, Guanjun and Yi, Taoran and Fang, Jiemin and Xie, Lingxi and Zhang, Xiaopeng and Wei, Wei and Liu, Wenyu and Tian, Qi and Wang, Xinggang},
  booktitle={CVPR},
  pages={20310--20320},
  year={2024},
  organization={IEEE}
}

@inproceedings{tu2026speede3dgs,
  title={Speede3dgs: speedy deformable 3D gaussian splatting with temporal pruning and motion grouping},
  author={Tu, Allen and Ying, Haiyang and Hanson, Alex and Lee, Yonghan and Goldstein, Tom and Zwicker, Matthias},
  booktitle={CVPR},
  pages={26083--26093},
  year={2026}
}

@inproceedings{ye2024absgs,
  title={Absgs: Recovering fine details in 3d gaussian splatting},
  author={Ye, Zongxin and Li, Wenyu and Liu, Sidun and Qiao, Peng and Dou, Yong},
  booktitle={ACM MM},
  pages={1053--1061},
  year={2024}
}

@inproceedings{zhang2024pixel,
  title={Pixel-gs: Density control with pixel-aware gradient for 3d gaussian splatting},
  author={Zhang, Zheng and Hu, Wenbo and Lao, Yixing and He, Tong and Zhao, Hengshuang},
  booktitle={ECCV},
  pages={326--342},
  year={2024},
  organization={Springer}
}

@inproceedings{huang20242d,
  title={2d gaussian splatting for geometrically accurate radiance fields},
  author={Huang, Binbin and Yu, Zehao and Chen, Anpei and Geiger, Andreas and Gao, Shenghua},
  booktitle={SIGGRAPH},
  pages={1--11},
  year={2024}
}

@inproceedings{hamdi2024ges,
  title={Ges: Generalized exponential splatting for efficient radiance field rendering},
  author={Hamdi, Abdullah and Melas-Kyriazi, Luke and Mai, Jinjie and Qian, Guocheng and Liu, Ruoshi and Vondrick, Carl and Ghanem, Bernard and Vedaldi, Andrea},
  booktitle={CVPR},
  pages={19812--19822},
  year={2024},
  organization={IEEE}
}
}


\end{document}